\PassOptionsToPackage{unicode}{hyperref}
\PassOptionsToPackage{hyphens}{url}
\PassOptionsToPackage{dvipsnames,svgnames,x11names}{xcolor}
\documentclass[
  12pt]{article}

\usepackage{amsmath,amssymb}
\usepackage{iftex}
\ifPDFTeX
  \usepackage[T1]{fontenc}
  \usepackage[utf8]{inputenc}
  \usepackage{textcomp} %
\else %
  \usepackage{unicode-math}
  \defaultfontfeatures{Scale=MatchLowercase}
  \defaultfontfeatures[\rmfamily]{Ligatures=TeX,Scale=1}
\fi
\usepackage{lmodern}
\ifPDFTeX\else  
\fi
\IfFileExists{upquote.sty}{\usepackage{upquote}}{}
\IfFileExists{microtype.sty}{%
  \usepackage[]{microtype}
  \UseMicrotypeSet[protrusion]{basicmath} %
}{}
\makeatletter
\@ifundefined{KOMAClassName}{%
  \IfFileExists{parskip.sty}{%
    \usepackage{parskip}
  }{%
    \setlength{\parindent}{0pt}
    \setlength{\parskip}{6pt plus 2pt minus 1pt}}
}{%
  \KOMAoptions{parskip=half}}
\makeatother
\usepackage{xcolor}
\makeatletter
\ifx\paragraph\undefined\else
  \let\oldparagraph\paragraph
  \renewcommand{\paragraph}{
    \@ifstar
      \xxxParagraphStar
      \xxxParagraphNoStar
  }
  \newcommand{\xxxParagraphStar}[1]{\oldparagraph*{#1}\mbox{}}
  \newcommand{\xxxParagraphNoStar}[1]{\oldparagraph{#1}\mbox{}}
\fi
\ifx\subparagraph\undefined\else
  \let\oldsubparagraph\subparagraph
  \renewcommand{\subparagraph}{
    \@ifstar
      \xxxSubParagraphStar
      \xxxSubParagraphNoStar
  }
  \newcommand{\xxxSubParagraphStar}[1]{\oldsubparagraph*{#1}\mbox{}}
  \newcommand{\xxxSubParagraphNoStar}[1]{\oldsubparagraph{#1}\mbox{}}
\fi
\makeatother

\usepackage{longtable,booktabs,array}
\usepackage{calc} %
\usepackage{etoolbox}
\makeatletter
\patchcmd\longtable{\par}{\if@noskipsec\mbox{}\fi\par}{}{}
\makeatother
\IfFileExists{footnotehyper.sty}{\usepackage{footnotehyper}}{\usepackage{footnote}}
\makesavenoteenv{longtable}
\usepackage{graphicx}
\makeatletter
\def\maxwidth{\ifdim\Gin@nat@width>\linewidth\linewidth\else\Gin@nat@width\fi}
\def\maxheight{\ifdim\Gin@nat@height>\textheight\textheight\else\Gin@nat@height\fi}
\makeatother
\setkeys{Gin}{width=\maxwidth,height=\maxheight,keepaspectratio}
\makeatletter
\def\fps@figure{htbp}
\makeatother

\makeatletter
\@ifpackageloaded{caption}{}{\usepackage{caption}}
\AtBeginDocument{%
\ifdefined\contentsname
  \renewcommand*\contentsname{Table of contents}
\else
  \newcommand\contentsname{Table of contents}
\fi
\ifdefined\listfigurename
  \renewcommand*\listfigurename{List of Figures}
\else
  \newcommand\listfigurename{List of Figures}
\fi
\ifdefined\listtablename
  \renewcommand*\listtablename{List of Tables}
\else
  \newcommand\listtablename{List of Tables}
\fi
\ifdefined\figurename
  \renewcommand*\figurename{Figure}
\else
  \newcommand\figurename{Figure}
\fi
\ifdefined\tablename
  \renewcommand*\tablename{Table}
\else
  \newcommand\tablename{Table}
\fi
}
\@ifpackageloaded{float}{}{\usepackage{float}}
\floatstyle{ruled}
\@ifundefined{c@chapter}{\newfloat{codelisting}{h}{lop}}{\newfloat{codelisting}{h}{lop}[chapter]}
\floatname{codelisting}{Listing}

\makeatother
\makeatletter
\@ifpackageloaded{caption}{}{\usepackage{caption}}
\@ifpackageloaded{subcaption}{}{\usepackage{subcaption}}
\makeatother

\ifLuaTeX
  \usepackage{selnolig}  %
\fi
\usepackage[]{natbib}
\usepackage{amsthm,enumerate,algorithm,algpseudocode}

\usepackage{hyperref}
\usepackage{bookmark}

\IfFileExists{xurl.sty}{\usepackage{xurl}}{} %
\AtBeginDocument{\apptocmd{\bibsection}{\addcontentsline{toc}{section}{\refname}}{}{}}
\ifdefined\pdfinfoomitdate
  \pdftrailerid{}
\fi
\hypersetup{hidelinks,pdfauthor={},pdfcreator={},pdfproducer={}}
\def\spacingset#1{\renewcommand{\baselinestretch}%
{#1}\small\normalsize}
\newcommand{\Var}{\operatorname{Var}}
\newtheorem{thm}{Theorem}[section]
\newtheorem{example}{Example}[section]
\newtheorem{definition}{Definition}[section]

\newtheorem{ass}{Assumption}[section]

\newtheorem{pro}{Proposition}[section]

\begin{document}
\spacingset{1}

{
  \title{\bf Structural Reinforcement Learning for Continuous-Time Mean--Variance Portfolio Selection with Latent Volatility}
  \author{Ming Cheng\textsuperscript{1,}\thanks{Email: \href{mailto:mcheng26@m.fudan.edu.cn}{\nolinkurl{mcheng26@m.fudan.edu.cn}}.}, Zhao Chen\textsuperscript{1,}\thanks{Email: \href{mailto:zchen_fdu@fudan.edu.cn}{\nolinkurl{zchen_fdu@fudan.edu.cn}}.}, and Christina Dan Wang\textsuperscript{2,}\thanks{Email: \href{mailto:christina.wang@nyu.edu}{\nolinkurl{christina.wang@nyu.edu}}.}\\
    \textsuperscript{1}School of Data Science, Fudan University\\
    \textsuperscript{2}NYU Shanghai}
\hypersetup{pdfauthor={}}
  \date{}
  \maketitle
}

\bigskip
\begin{abstract}
In continuous-time mean--variance portfolio selection, replacing spot variance with a consistent estimate based on realized variation can shift the limiting root of the martingale equation for policy evaluation.
We derive the bias and show how common shocks to wealth and volatility can generate it.
Averaging the instruments over a fixed window while retaining one-step value increments removes the asymptotic bias. We bound the difference between feasible and full-state moments for the same window. For a fixed policy with a correctly specified value function, we establish asymptotic normality of the parameter estimator.
For policy iteration and leverage-corrected actor--critic learning, we establish local bounds on the joint convergence of the policy and the multiplier for the mean constraint.
Simulations show that smoothing the instruments reduces bias in policy evaluation. In rolling out-of-sample tests on seven assets, the structural methods yield higher average annualized Sharpe ratios than constant-volatility benchmarks, both with and without transaction costs.
\end{abstract}
\noindent{\it Keywords:} Continuous-time reinforcement learning; Mean--variance optimization; Martingale orthogonality; Policy evaluation; Realized variation.
\vfill
\newpage
\spacingset{1.8} %
\section{Introduction}
In continuous-time mean--variance portfolio selection \citep{markowitz1952,zhou2000continuous}, an investor's holdings depend on the current level of risk and on how changes in risk covary with returns \citep{merton1973,chacko2005,liu2007}. Intraday prices provide information about both quantities \citep{fleming2001,fleming2003}. When volatility is latent, the investor uses the same price history to estimate risk, choose holdings and evaluate the resulting policy. We study how this dependence affects learning.
\par \citet{wang2020nicontinuous} formulate continuous-time mean--variance learning as an entropy-regularized control problem and establish convergence of Gaussian policy iteration in a constant-coefficient market. \citet{huang2026mv} study mean--variance learning with observable diffusion factors. Work on portfolio choice under stochastic volatility also considers noisy volatility proxies \citep{dai2026merton} and policy iteration with bounded portfolio weights \citep{nguyen2026volatility}.
\par Latent volatility poses a statistical problem even when the policy is fixed. The martingale equations of \citet{jia2022pe} pair an instrument known at the start of a period with the subsequent increment in value and accumulated reward. The increment subtracts the initial value, which depends on estimated volatility. The instrument may use the same estimate, and the returns used to construct it affect current wealth. The resulting covariances can accumulate as the observation grid becomes finer.
\par Related effects arise in high-frequency estimation. Local estimates of spot variance reflect both sampling variation and changes in variance within a block \citep{foster1996,jacod2013}. \citet{lixiu2016} correct nonlinear plug-in bias in integrated moments, and \citet{wangmykland2014} account for time averaging in leverage estimation. In diffusion estimation, \citet{abdulle2022filtered} and \citet{garegnani2023robust} filter the inputs to the weights while keeping the observed increments. In policy evaluation the dependence between the instrument and the value increment can change the limiting root of the estimating equation.
\par How evaluation errors affect subsequent policies depends on the update rule. \citet{jia2022pgac} develop actor--critic methods based on martingale equations, and \citet{jia2026discrete} study policy evaluation when actions are sampled at discrete times. \citet{tang2026regret} and \citet{jiao2026iteration} bound the effects of successive approximation errors on policy performance. \citet{yao2026lqr} obtain quadratic convergence to an empirical fixed point in linear--quadratic regulation and separate sampling and discretization errors. In our setting, estimated volatility enters both the equation used to evaluate a policy and the policy that generates the wealth path.
\par The main contributions of this paper are as follows. We first consider the benchmark case of observable volatility. Using the quadratic structure of the value function in wealth, we derive the optimal Gaussian policy and show how the leverage effect influences the mean holding. We prove that, for a fixed multiplier and the specified initial policy, exact policy iteration converges to the optimal policy and the policy values increase monotonically to the optimal value.
\par When only prices are observed, we estimate spot variance by realized variation per unit time. To isolate the effect of this substitution, we hold the policy fixed and derive the resulting bias in the martingale equation. Common shocks to returns and volatility can induce this bias even when the instrument depends only on wealth. Averaging the instruments over a fixed window removes the asymptotic bias. We give a sharp uniform bound relative to the full-state equation with the same window and establish local identification and inference for fixed-policy evaluation.
\par We then study how evaluation errors propagate as the policy and the multiplier for the mean constraint are updated jointly. We correct the actor update for the leverage effect. With fresh samples at each iteration, the local iteration error in the policy coefficients decreases quadratically for policy iteration and geometrically for the corrected actor--critic algorithm. The joint bound controls the loss relative to the regularized efficient frontier and the deviation of mean terminal wealth from its target.
\par In the fixed-policy experiment, smoothing reduces the bias in both estimated value coefficients. In most trading scenarios, structural methods achieve the highest annualized Sharpe ratios among the learning methods. In rolling out-of-sample tests from 2021 to 2025, they rank first on five of seven assets, both with and without transaction costs.
\par The remainder of the paper is organized as follows. Sections~\ref{sec:model} and~\ref{sec:structure} present the control problem and establish convergence under full observation. Section~\ref{sec:learning} develops policy evaluation and improvement with latent volatility. Sections~\ref{sec:simulation} and~\ref{sec:empirical} report the simulation and empirical results, respectively.

\section{Mean--Variance Control under Stochastic Volatility}\label{sec:model}
\subsection{The stochastic volatility model}
Fix a horizon \(T>0\) on a filtered probability space \((\Omega,\mathcal F,\mathbb F,\mathbb P)\) satisfying the usual conditions.
The risk-free asset has a constant short rate \(r\in\mathbb R\). The risky asset price \(S_t\) and its volatility \(\sigma_t\) satisfy
\begin{equation}
\begin{aligned}
 \frac{dS_t}{S_t}&=\mu(t,\sigma_t)\,dt+\sigma_t\,dW_t,
 & S_0&=s_0>0,\\
 d\sigma_t&=A(t,\sigma_t)\,dt+B(t,\sigma_t)\,dB_t,
 & \sigma_0&>0,
\end{aligned}
\label{eq:dynamics}
\end{equation}
where \(W,B\) are one-dimensional Brownian motions with \(d\langle W,B\rangle_t=\eta\,dt\), \(|\eta|\le1\).
Only the price \(S\) is observed, at discrete times. The market price of risk is
\(\rho(t,\sigma)=(\mu(t,\sigma)-r)/\sigma\), or \(\varrho(t,y)=\rho(t,e^y)\) in log coordinates.
Log volatility \(Y_t=\log\sigma_t\) satisfies \(dY_t=a(t,Y_t)\,dt+b(t,Y_t)\,dB_t\), where
\begin{equation}
 a(t,y)=e^{-y}A(t,e^y)-\tfrac12 e^{-2y}B(t,e^y)^2,\qquad
 b(t,y)=e^{-y}B(t,e^y).
\end{equation}
The generator of \(Y\) is \(\mathcal L=\tfrac12 b^2\partial_{yy}+a\partial_y\).
\subsection{Entropy-regularized relaxed control}
Let \(u_t\) be the discounted dollar amount invested in the risky asset. Under a strict control \(u\), discounted wealth satisfies
\begin{equation*}
 dx_t^u=\sigma_tu_t\{\rho(t,\sigma_t)\,dt+dW_t\},
 \qquad x_0^u=x_0\in\mathbb R.
\end{equation*}
For a target mean \(z\), the precommitted mean--variance problem minimizes \(\Var[x_T^u]\) over admissible strict controls subject to \(\mathbb E[x_T^u]=z\).
The terminal reward \(h(x;w)=-(x-w)^2+(w-z)^2\) incorporates the mean constraint through the multiplier \(w\in\mathbb R\).
\par Following \citet{wang2020rl}, we model exploration by a feedback density \(\pi(\cdot\mid t,x,\sigma;w)\) on \(\mathbb R\) with entropy and moments
\begin{equation*}
 \mathcal H(\pi)=-\int_{\mathbb R}\pi(u)\log\pi(u)\,du,\qquad
 m_j^\pi=\int_{\mathbb R}u^j\pi(u)\,du,\quad j=1,2.
\end{equation*}
Under relaxed control, discounted wealth satisfies
\begin{equation}
dX_t^\pi=\rho\sigma_t m_1^\pi\,dt+\sigma_t m_1^\pi\,dW_t
+\sigma_t\sqrt{m_2^\pi-(m_1^\pi)^2}\,dW_t^0,
\label{eq:relaxed-state-system-main}
\end{equation}
where \(W^0\) is a Brownian motion independent of \((W,B,\sigma)\). The coefficients and moments are evaluated at \((t,X_t^\pi,\sigma_t)\).
With quadratic penalty weight \(\lambda_R\ge0\) and exploration weight \(\lambda_E>0\), the running reward is
\begin{equation}
\bar r^\pi(t,x,\sigma)
=-\frac{\lambda_R}{2}\sigma^2m_2^\pi
+\lambda_E\mathcal H(\pi).
\label{eq:policy-averaged-reward}
\end{equation}
\begin{definition}\label{def:admissible-relaxed-policy}
Fix \(w\) and a continuous weight \(0<F\le1\) with \(F(T,\sigma)=1\).
A policy \(\pi\) belongs to \(\Pi\) if and only if its density is jointly measurable in \((u,t,x,\sigma)\), has finite second moment and entropy, and satisfies the following conditions.
For every initial state \((t,x,\sigma)\), equations \eqref{eq:dynamics} and \eqref{eq:relaxed-state-system-main} admit a unique weak solution with
\[
 \mathbb E_{t,x,\sigma}\!\left[
 |X_T^\pi-w|^2+\int_t^T|\bar r^\pi(s,X_s^\pi,\sigma_s)|\,ds\right]<\infty ,
\]
and \(\{F(\tau,\sigma_\tau)(X_\tau^\pi-w)^2:t\le\tau\le T\}\) is uniformly integrable over stopping times \(\tau\).
\end{definition}
The policy value and optimal value are
\begin{equation}
\begin{aligned}
 J^\pi(t,x,\sigma;w)&=\mathbb E_{t,x,\sigma}
 \left[h(X_T^\pi;w)+\int_t^T\bar r^\pi(s,X_s^\pi,\sigma_s)\,ds\right],\\
 J^*(t,x,\sigma;w)&=\sup_{\pi\in\Pi}J^\pi(t,x,\sigma;w).
\end{aligned}
\end{equation}

\section{Optimal Gaussian Feedback and Policy Iteration}\label{sec:structure}
\subsection{The leverage effect on optimal holdings}
For fixed \(w\) and fully observed volatility, the Hamilton--Jacobi--Bellman equation is
\begin{equation}
\begin{aligned}
 0&=J_t+AJ_\sigma+\frac12B^2J_{\sigma\sigma}\\
 &+\sup_{\pi\in\mathcal D(\mathbb R)}\int_{\mathbb R}
 \Bigl[\sigma u\{\rho J_x+\eta BJ_{x\sigma}\}
 +\frac12\sigma^2u^2(J_{xx}-\lambda_R)-\lambda_E\log\pi(u)\Bigr]\pi(u)\,du.
\end{aligned}
\end{equation}
The terminal condition is \(J(T,x,\sigma;w)=h(x;w)\), and \(\mathcal D(\mathbb R)\) consists of densities with finite second moment and entropy.
\begin{ass}\label{ass:primitive-growth-main}
\begin{enumerate}
\renewcommand{\theenumi}{\roman{enumi}}
\renewcommand{\labelenumi}{(\theenumi)}
\item The coefficients \(a,b,\varrho\) are locally H\"older continuous in \((t,y)\). Both \(a\) and \(b\) are globally Lipschitz in \(y\), uniformly in \(t\), with \(b>0\). For some \(C>0\) and \(m\ge0\), \(|\varrho(t,y)|\le C(1+|y|^m)\).
\item If \(\lambda_R=0\), let \(\widetilde{\mathcal L}=\mathcal L-2\eta b\varrho\,\partial_y\) denote the generator of the reference diffusion.
There exists a nonnegative \(\phi\in C^2(\mathbb R)\) of at most polynomial growth with \(\phi(y)\to\infty\) as \(|y|\to\infty\) and
\begin{equation}
\widetilde{\mathcal L}\phi\le c_0+c_1\phi,\qquad
b^2(\phi')^2\le c_2\phi,\qquad
\varrho^2\le d_0+d_1\phi,
\end{equation}
where \(c_0,c_2,d_0,d_1\ge0\) and \(c_1\in\mathbb R\). The solution of
\begin{equation}
R'=\tfrac12c_2R^2+c_1R+(2\eta^2-1)_+d_1,\qquad R(0)=0,
\end{equation}
remains finite on \([0,T]\).
\end{enumerate}
\end{ass}
\begin{pro}\label{pro:hjb}
Under Assumption~\ref{ass:primitive-growth-main}, there exist \(F,G\in C_{\rm loc}^{1,2}([0,T)\times(0,\infty))\) with \(0<F\le1\) such that, for the weight \(F\) in Definition~\ref{def:admissible-relaxed-policy},
\begin{equation*}
J^*(t,x,\sigma;w)=-F(t,\sigma)(x-w)^2+G(t,\sigma;w),
\end{equation*}
where \(F,G\) solve the reduced system
\begin{equation}\label{eq:reduced-fg-system}
\begin{aligned}
 0&=F_t+AF_\sigma+\frac12B^2F_{\sigma\sigma}
 -\frac{2(\rho F+\eta BF_\sigma)^2}{2F+\lambda_R},\\
 0&=G_t+AG_\sigma+\frac12B^2G_{\sigma\sigma}
+\frac{\lambda_E}{2}
\log\!\left(\frac{2\pi\lambda_E}
{\sigma^2(2F+\lambda_R)}\right),
\end{aligned}
\end{equation}
with \(F(T,\sigma)=1\) and \(G(T,\sigma;w)=(w-z)^2\).
The optimal feedback is
\begin{equation}
\pi^*=\mathcal N\!\left(
\frac{-2(\rho F+\eta BF_\sigma)(x-w)}
{\sigma(2F+\lambda_R)},
\frac{\lambda_E}{\sigma^2(2F+\lambda_R)}
\right).
\label{eq:optimal-Gaussian-main}
\end{equation}
For a deterministic initial state \((x_0,\sigma_0)\), the optimal terminal mean satisfies
\[
 \mathbb E X_T^{\pi^*(w)}=x_0+a_0(w-x_0),\qquad a_0=1-F(0,\sigma_0).
\]
If \(a_0>0\), the mean constraint determines \(w^*=x_0+(z-x_0)/a_0\).
\end{pro}
The market coefficients and \(\lambda_R\) determine \(F\) independently of \(\lambda_E\).
For \(\lambda_R=0\), the term \(\eta BF_\sigma\) in \eqref{eq:optimal-Gaussian-main} corresponds to the return shock coefficient in the stochastic Riccati equation of \citet{lim2004}.
\par The contribution of correlated shocks to the mean holding is \(\eta BJ^*_{x\sigma}/\{\sigma(2F+\lambda_R)\}\).
Under the leverage effect (\(\eta<0\)), this term is negative when the marginal value of wealth \(J_x^*=2F(w-x)\) increases with volatility and positive when it decreases.
At fixed \(J^*\) and exploration variance, omitting this term reduces the Hamiltonian by
\[
 \frac{2\eta^2B^2F_\sigma^2(x-w)^2}{2F+\lambda_R}.
\]
\par To compare policies obtained at different multipliers, fix the initial state and let \(\mu_\pi=\mathbb E X_T^\pi\). The regularized objective and its frontier are
\[
 \mathcal U(\pi)=-\Var(X_T^\pi)+\mathbb E\int_0^T\bar r_t^\pi\,dt,\qquad
 \mathcal U^*(b)=\sup_{\pi\in\Pi:\,\mu_\pi=b}\mathcal U(\pi).
\]
At the initial state, \(J^\pi(w)\) evaluates the fixed feedback kernel \(\pi\) with multiplier \(w\) in the terminal reward. For \(a_0>0\), Proposition~\ref{pro:hjb} gives
\begin{equation}\label{eq:frontier-gap}
 d(\pi;w)=J^*(w)-J^\pi(w)
 =\mathcal U^*(\mu_\pi)-\mathcal U(\pi)
   +\frac{\{\mu_\pi-z-a_0(w-w^*)\}^2}{a_0}.
\end{equation}
Thus \(d(\pi;w^*)\) measures both the loss relative to the frontier at \(\mu_\pi\) and the squared deviation of \(\mu_\pi\) from \(z\).
\subsection{Convergence of exact policy iteration}
For \(\pi\in\Pi\) with \(J^\pi\in C_{\rm loc}^{1,2,2}\) and \(\lambda_R-J_{xx}^\pi>0\), pointwise maximization of the entropy-regularized Hamiltonian gives the Gaussian Gibbs update \citep{wang2020nicontinuous,jia2023qlearning}
\begin{equation}
\widetilde\pi
=\mathcal N\!\left(
\frac{\rho J_x^\pi+\eta BJ_{x\sigma}^\pi}
{\sigma(\lambda_R-J_{xx}^\pi)},
\frac{\lambda_E}{\sigma^2(\lambda_R-J_{xx}^\pi)}\right).
\label{eq:improved-policy-general}
\end{equation}
For \(J^\pi=-F^\pi(x-w)^2+G^\pi\), this update preserves the policy class
\begin{equation}
\pi=\mathcal N\bigl(-K(t,\sigma)(x-w),V(t,\sigma)\bigr).
\label{eq:pi-gaussian}
\end{equation}
Let \(\Pi_I\) be projection onto \(I=[v_-,v_+]\), \(0<v_-<v_+<\infty\), or the identity for \(I=(0,\infty)\).
With \(w\) and \(\lambda_R\) fixed, initialize
\[
 K_0=0,\qquad V_0=\Pi_I\!\left(\frac{\lambda_E}{\sigma^2(2+\lambda_R)}\right).
\]
Given the exact value \(J^{\pi_n}=-F_n(x-w)^2+G_n\), update
\begin{equation}
 K_{n+1}=\frac{2\{\rho F_n+\eta B(F_n)_\sigma\}}
 {\sigma(2F_n+\lambda_R)},\qquad
 V_{n+1}=\Pi_I\!\left(\frac{\lambda_E}{\sigma^2(2F_n+\lambda_R)}\right).
\label{eq:KV-policy-update}
\end{equation}
\begin{thm}\label{thm:structural-iteration}
Suppose Assumption~\ref{ass:primitive-growth-main} holds. For \(I=[v_-,v_+]\), assume further that for some \(p>1\) and every compact \(\mathcal K\subset[0,T]\times\mathbb R\),
\begin{equation}
\sup_{(t,y)\in\mathcal K}
\mathbb E_{t,y}\!\left[\int_t^T e^{2p Y_s}\,ds\right]<\infty .
\label{eq:projected-source-moment}
\end{equation}
The iterates \eqref{eq:KV-policy-update} with the stated initialization are admissible, with finite values and \(0<F_n\le1\).
\par\noindent\textup{(i)} For \(I=(0,\infty)\),
\begin{equation}
J^{\pi_n}\uparrow J^*,\qquad
F_n\downarrow F,\qquad G_n\uparrow G,
\end{equation}
with limits as in Proposition~\ref{pro:hjb}. The values converge locally uniformly on \([0,T]\times\mathbb R\times(0,\infty)\).
On \([0,T)\times(0,\infty)\), \((F_n,G_n)\to(F,G)\) in \(C_{\rm loc}^{1,2}\) and \((K_n,V_n)\) converges locally uniformly to the coefficients in \eqref{eq:optimal-Gaussian-main}.
Thus \(\pi_n(\cdot\mid t,x,\sigma;w)\Rightarrow\pi^*(\cdot\mid t,x,\sigma;w)\) for each \(t<T\), \(x\in\mathbb R\) and \(\sigma>0\).
\par\noindent\textup{(ii)} For \(I=[v_-,v_+]\), the same conclusions hold for the constrained optimum \(J^{*,I}\). The coefficient \(F\) and optimal mean holding are unchanged, and the optimal variance is \(V^{*,I}=\Pi_I(V^*)\), with \(V^*\) as in \eqref{eq:optimal-Gaussian-main}.
\par\noindent\textup{(iii)} For either variance specification, suppose \(a_0>0\) and take \(w_0\in\mathbb R\), a positive integer \(D\) and \(0<\gamma_w a_0<2\). Use \(w_k\) in iterations \(kD\le n<(k+1)D\) and update
\[
 w_{k+1}=w_k-\gamma_w\left(\frac1D\sum_{n=kD}^{(k+1)D-1}\mu_{\pi_n}-z\right).
\]
Then \(w_k\to w^*\), \(\mu_{\pi_n}\to z\) and \(\mathcal U(\pi_n)\to\mathcal U^*(z)\), where the frontier is taken over policies with variance in \(I\).
\end{thm}
\begin{example}\label{ex:logvariance}
For \(\lambda_R=0\), consider the log Ornstein--Uhlenbeck (OU) model \citep[cf.][]{kim1998sv,kim1996}
\[
 dY_t=\kappa(\bar Y-Y_t)\,dt+\nu\,dB_t,\qquad
 \varrho(y)=\beta_0+\beta_1y,\qquad \kappa,\nu>0 .
\]
Following the quadratic specification of \citet{liu2007}, write \(s=T-t\) and
\[
 L_s(y)=\alpha_sy^2+a_{1,s}y+\gamma_s,\qquad H_s(y)=p_sy^2+q_sy+r_s .
\]
Under Assumption~\ref{ass:primitive-growth-main}, \eqref{eq:reduced-fg-system} reduces to six ordinary differential equations with zero initial values and a finite solution on \([0,T]\). The optimal value and feedback are
\begin{equation}
\begin{aligned}
 &J^*(t,x,e^y;w)=-e^{L_s(y)}(x-w)^2+(w-z)^2+H_s(y),\\
 &\pi^*=\mathcal N\!\left(
 -e^{-y}\{\varrho(y)+\eta\nu L_s'(y)\}(x-w),
 \tfrac{\lambda_E}{2}e^{-2y-L_s(y)}\right).
\end{aligned}
\label{eq:case2-policy-main}
\end{equation}
\end{example}
\par Appendix~A derives the optimal feedback. Appendix~B gives sufficient conditions for \(J^{\widetilde\pi}\ge J^\pi\) and proves convergence of exact policy iteration.

\section[Policy Evaluation and Improvement with Latent Volatility]{Policy Evaluation and Improvement\\with Latent Volatility}\label{sec:learning}
\subsection{Bias in martingale moments from estimating spot variance}\label{sec:rv-bias}
Fix an admissible policy \(\pi\) and a multiplier \(w\). We first derive the bias in martingale moments when estimated volatility replaces the latent state. For a candidate value with terminal payoff \(h(x;w)\), define
\begin{equation}\label{eq:mo-decomposition}
 M_t^\psi=J^\psi(t,X_t,\sigma_t;w)+\int_0^t\bar r^\pi(s,X_s,\sigma_s)\,ds .
\end{equation}
At the policy value \(J^\pi\), \(M^\pi\) is a martingale. \citet{jia2022pe} use this property to derive the martingale loss (ML) and martingale orthogonality (MO) conditions. With \(\mathcal L^\pi\) denoting the state generator including the time derivative, the full-state moment for a square-integrable predictable instrument \(Z\) is
\[
 \mathcal M_0^\psi(Z)
 =\mathbb E\int_0^T Z_t(\mathcal L^\pi J^\psi+\bar r^\pi)_t\,dt .
\]
For bounded \(Z\) and a square-integrable martingale part of \(M^\psi\), this equals \(\mathbb E\int_0^T Z_t\,dM_t^\psi\).
Divide \(n=N_nk_n\) equally spaced log price increments into \(N_n\) blocks of duration \(h_n=T/N_n\). At each decision time \(t_i=ih_n\), estimate spot variance using realized variation (RV) per unit time over the preceding block,
\begin{equation}\label{eq:RV-i-current}
 \widehat\sigma_i^2=\frac1{h_n}\sum_{j=(i-1)k_n+1}^{ik_n}
 \left(\log\frac{S_{j\Delta_n}}{S_{(j-1)\Delta_n}}\right)^2,\qquad 1\le i\le N_n ,
\end{equation}
where \(\Delta_n=T/n\). Presample returns give the initial estimate. For a state function \(U\), \(U_t\) denotes evaluation along the true state path. In \(\widehat U_i\) we replace current volatility by \(\widehat\sigma_i\) along the same wealth path under \(\pi\).
For square-integrable instruments known at the decision time, the feasible martingale orthogonality (FMO) equation uses the population moment
\begin{equation}\label{eq:feasible-one-step-increment}
 \mathrm{FMO}_n^\psi(Z^n)=\mathbb E\sum_{i=0}^{N_n-1} Z_i^n\Delta\widehat M_{i+1}^\psi,\qquad
 \Delta\widehat M_{i+1}^\psi=\widehat J_{i+1}^\psi-\widehat J_i^\psi+h_n\widehat r_i .
\end{equation}
Extend grid processes by their left endpoint values. We use \(\mathbb E_i\) for expectation conditional on \(\mathcal F_{t_i}\) and \(\|\cdot\|_2,\|\cdot\|_{2,T}\) for the norms in \(L^2(d\mathbb P)\) and \(L^2(dt\,d\mathbb P)\), respectively.
\begin{ass}\label{ass:eval}
As \(N_n,k_n\to\infty\), the following conditions hold uniformly over a compact parameter set with \(e_n=N_n^{-1/2}+k_n^{-1/2}\) and some \(\epsilon>0\).
\par\noindent\textup{(i)} The process in \eqref{eq:mo-decomposition} satisfies
\[
 dM_t^\psi=(\mathcal L^\pi J^\psi+\bar r^\pi)_t\,dt+d\mathcal N_t^\psi ,
\]
where \(\mathcal N^\psi\) is a square-integrable martingale and the drift has uniformly bounded second moments.
\par\noindent\textup{(ii)} For \(U=J^\psi,\bar r^\pi\) and each state function \(\zeta\) used to construct instruments, \(U_t,\widehat U_0\) have bounded second moments and, for \(0\le s<t\le T\) and \(1\le i\le N_n\),
\[
\begin{aligned}
 \|U_t-U_s\|_2 &\le C\sqrt{t-s},
 &\|\mathbb E[U_t-U_s\mid\mathcal F_s]\|_2 &\le C(t-s),\\
 \|\widehat U_i-U_{t_i}\|_{2+\epsilon} &\le Ce_n,
 &\|\mathbb E_{i-1}[\widehat U_i-U_{t_i}]\|_2 &\le Ce_n^2 .
\end{aligned}
\]
\end{ass}
\begin{thm}\label{thm:fmo-bias}
Under Assumption~\ref{ass:eval}, fix \(\psi\). Take \(Z_0^n=0\) and \(Z_i^n=\widehat\zeta_i\) for \(i\ge1\). Suppose volatility paths are strictly positive, the coefficients in \eqref{eq:dynamics} and \eqref{eq:relaxed-state-system-main} are continuous along the paths, \(J^\psi\in C^{1,2}\) and \(\zeta\in C^1\). If \((k_nh_n)^{-1}\to\omega<\infty\), then
\begin{equation}\label{eq:fmo-limit}
\begin{aligned}
 \mathrm{FMO}_n^\psi(Z^n)-\mathcal M_0^\psi(\zeta)
 &\longrightarrow\mathcal B_\omega(\zeta),\\
 \mathcal B_\omega(\zeta)
 &=\mathbb E\int_0^T \sigma_t J_\sigma^\psi
 \left\{\frac{\eta Bm_1^\pi}{2}\zeta_x
 +\left(\frac{B^2}{6\sigma_t^2}-\frac{\omega}{2}\right)\sigma_t\zeta_\sigma\right\}dt ,
\end{aligned}
\end{equation}
where all terms in the integrand are evaluated at \((t,X_t,\sigma_t)\).
\end{thm}
The three terms in \eqref{eq:fmo-limit} arise from common shocks to wealth and volatility, averaging within blocks and discrete price sampling. The first term can be nonzero even when the instrument depends only on wealth.
\subsection{Policy evaluation with smoothed instruments}
We reduce the bias in Theorem~\ref{thm:fmo-bias} by averaging the instruments over a window of width \(\tau=\ell h_n\). For \(H_i=\widehat\zeta_i\) at \(i\ge1\), \(H_0=0\) or \(\widehat\zeta_0\), and \(H_i=0\) at \(i<0\), define
\[
 (S_\ell H)_i=\frac1\ell\sum_{j=0}^{\ell-1}H_{i-j},\qquad
 (A_\tau\zeta)_t=\frac1\tau\int_{(t-\tau)^+}^t\zeta_s\,ds .
\]
Given the history at \(t_{i-1}\), only \(H_i/\ell\) can covary with the error in \(\widehat J_i^\psi\). The smoothed feasible martingale orthogonality (SFMO) equation sets \(\mathrm{FMO}_n^\psi(S_\ell H)\) to zero. Its full-state counterpart uses the moment
\[
 \mathcal M_\tau^\psi(\zeta)=\mathcal M_0^\psi(A_\tau\zeta)
 =\frac1\tau\mathbb E\int_0^T\zeta_t
 (M_{(t+\tau)\wedge T}^\psi-M_t^\psi)\,dt .
\]
Since \(M^\pi\) is a martingale, for every \(0<\tau\le T\),
\[
 \mathbb E\!\left[M_{(t+\tau)\wedge T}^\pi-M_t^\pi\mid\mathcal F_t\right]=0
 \quad\Longrightarrow\quad \mathcal M_\tau^\pi(\zeta)=0 .
\]
\begin{thm}\label{thm:rv-instruments}
Under Assumption~\ref{ass:eval}, for any fixed-dimensional instrument,
\begin{equation}\label{eq:sfmo-bound}
 \sup_\psi\left\|\mathrm{FMO}_n^\psi(S_\ell H)-\mathcal M_\tau^\psi(\zeta)\right\|
 \le C e_n^2/\tau,\qquad 1\le\ell\le N_n .
\end{equation}
For \(\zeta=\nabla_\psi J^\psi\), take \(\tau\in[\tau_0,T]\) with \(\tau_0>0\). Suppose \(J^\psi\) is continuously differentiable in the process norm near an interior point \(\psi_0\) and
\[
 G_\pi(\psi_0)=\mathbb E\int_0^T
 \nabla_\psi J_t^{\psi_0}(\nabla_\psi J_t^{\psi_0})^\top dt\succ0 .
\]
On a sufficiently small closed ball \(\mathcal B\) about \(\psi_0\), suppose the feasible moment is continuous. Any minimizer \(\psi_{n,\tau}\) of its norm on \(\mathcal B\) satisfies, uniformly over these windows,
\[
 \|\psi_{n,\tau}-\psi_0\|+\|J^{\psi_{n,\tau}}-J^\pi\|_{2,T}
 \le C\big(\|J^{\psi_0}-J^\pi\|_{2,T}+e_n^2\big).
\]
If \(J^{\psi_0}=J^\pi\), the full-state equations locally identify \(\psi_0\) and the feasible equations have local roots for all sufficiently large \(n\).
\end{thm}
Fix the policy, multiplier and auxiliary parameters. Draw \(N\) independent copies of the price and wealth paths in \eqref{eq:dynamics} and \eqref{eq:relaxed-state-system-main}. A bar over \(Q\) denotes the average over paths. With the value gradient as the instrument, the feasible and full-state estimating functions on each path are
\begin{equation}\label{eq:path-score}
 Q_{n,\tau}(\psi)=\tau\sum_{i=0}^{N_n-1}(S_\ell H)_i\Delta\widehat M_{i+1}^\psi,\qquad Q_\tau(\psi)=\int_0^T \nabla_\psi J_t^\psi
 (M_{(t+\tau)\wedge T}^\psi-M_t^\psi)\,dt .
\end{equation}
For \(\tau=T\) and \(H_0=\nabla_\psi\widehat J_0^\psi\), reversing the sums gives
\[
 Q_{n,T}(\psi)
 =-\nabla_\psi\!\left[
 \frac{h_n}{2}\sum_{i=0}^{N_n-1}
 \left\{h(X_T;w)+h_n\sum_{j=i}^{N_n-1}\widehat r_j-\widehat J_i^\psi\right\}^{2}
 \right].
\]
The loss in brackets compares each estimated value with the realized reward from that time to \(T\). Its average over paths gives the sample feasible martingale loss (FML). The first-order condition \(\overline Q_{n,T}(\psi)=0\) is the full-window SFMO equation.
\begin{thm}\label{thm:fixed-inference}
Under the conditions of Theorem~\ref{thm:rv-instruments}, suppose \(J^{\psi_0}=J^\pi\) and \(Q_{n,\tau}\in C^2(\mathcal B)\). For some \(\epsilon>0\), assume \(\mathbb E\|Q_{n,\tau}\|_{C^2(\mathcal B)}^{2+\epsilon}\le C\) uniformly over all sufficiently large \(n\) and \(\tau\in[\tau_0,T]\).
Let \(N,N_n,k_n\to\infty\) and \(\tau\to\tau_*\) in \([\tau_0,T]\).
The population root \(\psi_{n,\tau}\) is locally unique for all sufficiently large \(n\). With probability tending to one the sample equation \(\overline Q_{n,\tau}(\psi)=0\) has a unique local root \(\widehat\psi\), and
\begin{equation}\label{eq:fixed-clt}
 \sqrt N(\widehat\psi-\psi_{n,\tau})
 \ \Longrightarrow\ \mathcal N\!\left(0,\Gamma_{\tau_*}^{-1}
 \Var\{Q_{\tau_*}(\psi_0)\}\Gamma_{\tau_*}^{-\top}\right),
\end{equation}
where \(\Gamma_\tau=-\partial_\psi\mathbb E Q_\tau(\psi)|_{\psi=\psi_0}\).
If \(\sqrt N e_n^2\to0\), the same limit holds with centering at \(\psi_0\).
\end{thm}
When \(N_n\asymp k_n\asymp\sqrt n\), the population error under correct specification is \(O(n^{-1/2})\), so \(N=o(n)\) suffices for centering at \(\psi_0\). The sample Jacobian and covariance of the feasible estimating functions at \(\widehat\psi\) give consistent standard errors.
\subsection{Joint convergence of the policy and the multiplier}\label{sec:local-policy-loss}
We study how value estimation affects the rate of policy improvement and the joint convergence of the policy and the multiplier. Under Assumption~\ref{ass:primitive-growth-main}, fix the initial state, take \(I=(0,\infty)\) and assume \(a_0>0\). Consider the value family
\[
 J^{\psi,\xi}(t,x,\sigma;w)
 =-F^{\psi,\xi}(t,\sigma)(x-w)^2+G_0^{\psi,\xi}(t,\sigma)+(w-z)^2 .
\]
Equation~\eqref{eq:KV-policy-update} gives \(\pi^{\psi,\xi}\) from \(F^{\psi,\xi}\), the market price of risk \(\rho^{\psi,\xi}\) and the leverage coefficient \((\eta B)^\xi\). The diffusion and correlation estimates \(\widehat\xi\) remain fixed during training.
\begin{ass}\label{ass:local-policy}
For every \(w\) in a compact interval \(\mathcal W\) containing \(w^*\), the same parameters \((\psi_*,\xi_*)\) give the true market coefficients, \(J^*\) and \(\pi^*\). Nearby policies are admissible, and
\begin{equation}\label{eq:policy-rank}
 \Gamma_F=\mathbb E\int_0^T \nabla_\psi F^{\psi_*,\xi_*}(t,\sigma_t)
 \nabla_\psi F^{\psi_*,\xi_*}(t,\sigma_t)^\top dt\succ0 .
\end{equation}
\end{ass}
For intermediate policies, the family may be misspecified. The policy loss and the error in \(\widehat\xi\) bound the approximation error in Theorem~\ref{thm:rv-instruments}.
\par The value and policy parameters \(\psi_m,\phi_m\) lie in a closed ball \(\mathcal B\) with \(\psi_*\) in its interior. For \(kD<m\le(k+1)D\), fix \(w_k\in\mathcal W\) and take \(\pi_m=\pi^{\phi_m,\widehat\xi}(\cdot\,;w_k)\) with loss \(d_m=d(\pi_m;w_k)\). Write \(\Pi_{\mathcal B}\) and \(\Pi_{\mathcal W}\) for the respective Euclidean projections.
Choose \(\tau\in[\tau_0,T]\) before drawing \(N\) fresh independent price paths per batch. At each decision time, sample actions using estimated volatility and update wealth. Fit \(\psi_{m+1}\) by SFMO or FML over \(\mathcal B\), bounding the empirical moment norm by a fixed multiple of the sum of its minimum and \(\delta_N\ge0\). For FML, a loss within \(\delta_N^2\) of its sample minimum also suffices.
\par Stochastic volatility policy iteration (SVPI) sets \(\phi_m=\psi_m\). Stochastic volatility actor--critic learning (SVAC) averages the leverage-corrected actor update directions at \((\psi_m,\phi_m)\) over the batch and takes a projected step. We integrate over the current action with the value coefficients fixed at the start of the holding period and use discounted returns and their squares to estimate the drift and variance terms.
Starting at \(w_0\in\mathcal W\), we replace the population means in Theorem~\ref{thm:structural-iteration}\textup{(iii)} with batch means of terminal wealth \(\overline X_{T,m}\) and update
\begin{equation}\label{eq:multiplier-update}
 w_{k+1}=\Pi_{\mathcal W}\!
 \left[w_k-\gamma_w\left\{\frac1D\sum_{m=kD+1}^{(k+1)D}\overline X_{T,m}-z\right\}\right],
 \qquad 0<\gamma_w a_0<2 .
\end{equation}
After \(M\) batches, \(\pi_{M+1}\) uses \(w_K\) with \(K=\lfloor M/D\rfloor\). Write \(\mathbb E_0^{\rm tr}\) for expectation given the initial values and \(\widehat\xi\).
\begin{thm}[Local convergence of SVPI and SVAC]\label{thm:svpi-multi}
Under Assumption~\ref{ass:local-policy} and the conditions of Appendix~C.5, fix \(D\) in \eqref{eq:multiplier-update} and, for SVAC, a sufficiently small step size \(\gamma>0\). For a small enough \(\mathcal B\), \(\widehat\xi\) close enough to \(\xi_*\) and a sufficiently fine grid, the bounds below hold uniformly over prespecified \(M\ge1\).
\par\noindent\textup{(i)} For \(d_{M+1}=d(\pi_{M+1};w_K)\), there exist \(A>0\) and \(0<\rho_{\rm ac}<1\) such that \(A d_1<1\) and
\[
\begin{aligned}
 &\mathbb E_0^{\rm tr}\!\Big[
 \|\psi_{M+1}-\psi_*\|^2+\|\phi_{M+1}-\psi_*\|^2+d_{M+1}\Big]
 \le C\big(\|\widehat\xi-\xi_*\|^2+e_n^4+N^{-1}+\delta_N^2\big)\\
 &\qquad{}+C\begin{cases}
 (A d_1)^{2^M}, & \mathrm{SVPI},\\
 \rho_{\rm ac}^{M}\big(\|\psi_1-\psi_*\|^2+\|\phi_1-\psi_*\|^2\big), & \mathrm{SVAC}.
 \end{cases}
\end{aligned}
\]
\par\noindent\textup{(ii)} Hold \(\pi_{M+1}\) fixed and set the multiplier in the terminal reward to \(w^*\). For some \(0<q<1\),
\begin{equation}\label{eq:local-final-bound}
\begin{aligned}
 &\mathbb E_0^{\rm tr}\!\Big[
 \|\psi_{M+1}-\psi_*\|^2+\|\phi_{M+1}-\psi_*\|^2+|w_K-w^*|^2\\
 &\qquad{}+\|J^{\psi_{M+1},\widehat\xi}(\cdot\,;w_K)-J^*(\cdot\,;w^*)\|_{2,T}^2
      +d(\pi_{M+1};w^*)\Big]\\
 &\le C\Big\{q^{2K}\big(\|\psi_1-\psi_*\|^2+\|\phi_1-\psi_*\|^2+|w_0-w^*|^2\big)
 +\|\widehat\xi-\xi_*\|^2+e_n^4+N^{-1}+\delta_N^2\Big\}.
\end{aligned}
\end{equation}
\end{thm}
At \(w_K\), the iteration error decays quadratically for SVPI and geometrically for SVAC. The value norm in \eqref{eq:local-final-bound} uses an independent continuous wealth path under \(\pi_{M+1}\). By \eqref{eq:frontier-gap}, this bound controls the frontier gap at the achieved mean and the squared deviation from the target. For \(N_n\asymp k_n\asymp\sqrt n\), the grid and sampling terms are \(O(n^{-1})\) and \(O(N^{-1})\), uniformly in \(M\).
\subsection{Policy learning from high-frequency returns}
At time \(t_i\) on path \(b\), the Gaussian policy \(\mathcal N(\mu_{b,i},V_{b,i})\) gives the estimated running reward in \eqref{eq:policy-averaged-reward} as
\begin{equation}\label{eq:alg-running-reward}
 \widehat r_{b,i}=-\frac{\lambda_R}{2}\widehat\sigma_{b,i}^2(\mu_{b,i}^2+V_{b,i})
 +\frac{\lambda_E}{2}\log(2\pi e V_{b,i}).
\end{equation}
With \(h_i=t_{i+1}-t_i\) and \(H_j=\nabla_\psi\widehat J_j^{\psi,\widehat\xi}\) on each path, the two instruments are
\begin{equation}\label{eq:grid-instrument}
 Z_i^n=\left\{
 \begin{array}{@{\;}l@{\qquad}l@{\quad}l@{}}
 (S_\ell H)_i, & \mathrm{SFMO}, & \tau=\ell T/N_n,\\
 T^{-1}\sum_{j=0}^i h_j H_j, & \mathrm{FML}, & \tau=T .
 \end{array}\right.
\end{equation}
SFMO also permits \(H_0=0\). Holding paths and rewards fixed, use \(h_i\) in \eqref{eq:feasible-one-step-increment} to form
\begin{equation}\label{eq:critic-directions}
 \widehat m(\psi,\widehat\xi)=\frac1N\sum_{b=1}^N\sum_{i=0}^{N_n-1}
 Z_{b,i}^n(\psi,\widehat\xi)\Delta\widehat M_{b,i+1}^{\psi,\widehat\xi}.
\end{equation}
SVPI uses the fitted value in \eqref{eq:KV-policy-update}. For SVAC, integrating over the current action with the value coefficients fixed at the start of the holding period gives
\begin{equation}\label{eq:ac-actor-direction}
 g_i=-\widehat F_i^{\psi_m,\widehat\xi}
 \{2(X_i-w)R_{i+1}\nabla_\phi\widehat m_{1,i}
       +R_{i+1}^2\nabla_\phi\widehat m_{2,i}\}
 +h_i\{\widehat\sigma_i\widehat\eta\,\widehat B_i
 \widehat J_{x\sigma,i}^{\psi_m,\widehat\xi}\nabla_\phi\widehat m_{1,i}
 +\nabla_\phi\widehat r_i\}.
\end{equation}
Here \(R_{i+1}\) is the discounted return from \(t_i\) to \(t_{i+1}\) and \(\widehat B_i=B^{\widehat\xi}(t_i,\widehat\sigma_i)\). Differentiate \(\widehat m_{1,i}=\mu_i\), \(\widehat m_{2,i}=\mu_i^2+V_i\) and the reward at \((\phi_m,\widehat\xi)\) with the initial state of the period fixed. Averaging over the batch gives
\[
 \widehat g_m^\phi=\frac1N\sum_{b=1}^N\sum_{i=0}^{N_n-1}g_{b,i},\qquad
 \phi_{m+1}=\Pi_{\mathcal B}(\phi_m+\gamma\widehat g_m^\phi).
\]
Appendix~C gives the proofs and the derivation of the actor update.
\begin{algorithm}[H]
\renewcommand{\baselinestretch}{1.2}\small
\algrenewcommand\algorithmicindent{1.2em}
\caption{Policy iteration and actor--critic algorithms with feasible martingale moments}
\label{alg:feasible-policy-iteration}
\begin{algorithmic}[1]
\Require Training prices, \(x_0,z,T,\{t_i\}\), value and policy families, window \(\tau\) and \(H_0\), ball \(\mathcal B\), interval \(\mathcal W\), solver, update rule and initial values, \(M,N,\gamma,w_0,\gamma_w,D\).
\State Pair the volatility estimate from trailing RV at \(t_i\) with \(R_{i+1}\).
\State Estimate and fix \(\widehat\xi\). Initialize \(\psi_1,\phi_1\) and \(w=w_0\), with \(\phi_1=\psi_1\) for SVPI.
\For{\(m=1,\ldots,M\)}
  \State Use \(\pi_m=\pi^{\phi_m,\widehat\xi}(\cdot\,;w)\).
  \State Sample \(N\) price paths of length \(T\), each with a presample block. Set \(X_{b,0}=x_0\).
  \For{\(i=0,\ldots,N_n-1\) on each path \(b\)}
    \State Compute \(Z_{b,i}^n(\psi,\widehat\xi)\) by \eqref{eq:grid-instrument} and use \eqref{eq:alg-running-reward} for \(\widehat r_{b,i}\).
    \State Draw \(U_{b,i}\sim\pi_m(\cdot\mid t_i,X_{b,i},\widehat\sigma_{b,i};w)\).
    \State Set \(X_{b,i+1}=X_{b,i}+U_{b,i}R_{b,i+1}\) and record \(\widehat\sigma_{b,i+1}\).
    \State Compute \(\Delta\widehat M_{b,i+1}^{\psi,\widehat\xi}\) with step \(h_i\) in \eqref{eq:feasible-one-step-increment} and the terminal payoff at \(T\).
  \EndFor
  \State Form \(\widehat m(\psi,\widehat\xi)\) by \eqref{eq:critic-directions} and record the batch mean of terminal wealth \(\overline X_{T,m}\).
  \State Starting at \(\psi_m\), fit the empirical moment or the FML loss over \(\mathcal B\) to obtain \(\psi_{m+1}\).
  \If{using SVPI}
    \State Set \(\phi_{m+1}=\psi_{m+1}\) and update the feedback coefficients by \eqref{eq:KV-policy-update}.
  \Else
    \State Evaluate \(\widehat g_m^\phi\) at \((\psi_m,\phi_m,\widehat\xi)\) by \eqref{eq:ac-actor-direction} and set \(\phi_{m+1}=\Pi_{\mathcal B}(\phi_m+\gamma\widehat g_m^\phi)\).
  \EndIf
  \If{\(D\mid m\)}
    \State Update \(w\) by \eqref{eq:multiplier-update} using the last \(D\) batches.
  \EndIf
\EndFor
\Ensure Value and policy evaluated at the final \(w\), together with \(w\) and \(\widehat\xi\).
\end{algorithmic}
\end{algorithm}

\section{Simulation Study}
\label{sec:simulation}
We use the log-OU model of Example~\ref{ex:logvariance} with \(\kappa=3\), \(\nu=2\), \(Y_0=\bar Y=\log(0.15)\), \(\lambda_E=0.005\) and \(\lambda_R=0\). Unless otherwise stated, \(T=1/12\) and \(\eta=-0.5\). Here and in Section~\ref{sec:empirical}, SFMO uses \(\ell=\lceil N_n/2\rceil\) by default.
\subsection{Bias and correction in fixed-policy evaluation}\label{sec:fixed-valuation}
We set \(r=\rho=0\) and \(w=z=x_0=1\) and fix the policy \(\pi_t=\mathcal N(a/\sigma_t,q/\sigma_t^2)\) with \(a=0.05\) and \(q=0.0025\). We fit the value function
\[
 J^{\alpha,\beta}
 =J^\pi+(\alpha+1)\lambda_E\frac{1-e^{-\kappa(T-t)}}{\kappa}(\log\sigma-\bar Y)
 +\beta(T-t)(x-x_0).
\]
We use the value gradient as the instrument to estimate \(\alpha\) and \(\beta\) jointly. At the true coefficients \((-1,0)\), Theorem~\ref{thm:fmo-bias} attributes the bias in the equation for \(\alpha\) to within-block averaging and discrete price sampling. Although \(\partial_\beta J\) depends only on time and wealth, common shocks to wealth and volatility induce bias in the equation for \(\beta\).
\par For each grid, Table~\ref{tab:fixed-policy-recovery} summarizes 1,000 independent replications with 500 paths per replication. As the grid becomes finer, the mean unsmoothed estimates approach the limiting root \((-0.2389,0.0467)\), while the mean estimates for half-window SFMO and full-window FML approach the true coefficients.
\begin{table}[H]
\centering
\caption{Mean estimates (standard deviations) and coverage of \(95\%\) joint confidence regions}
\label{tab:fixed-policy-recovery}
\begin{tabular*}{\linewidth}{@{\extracolsep{\fill}}rrrrrrrrr@{}}
\toprule
& \multicolumn{2}{c}{Unsmoothed \((\ell=1)\)} & \multicolumn{2}{c}{SFMO} & \multicolumn{2}{c}{FML} & \multicolumn{2}{c}{Coverage (\%)} \\
\cmidrule(lr){2-3}\cmidrule(lr){4-5}\cmidrule(lr){6-7}\cmidrule(lr){8-9}
\(N_n=k_n\) & \(\widehat\alpha\) & \(\widehat\beta\) & \(\widehat\alpha\) & \(\widehat\beta\) & \(\widehat\alpha\) & \(\widehat\beta\) & SFMO & FML \\
\midrule
32 & \(-0.2718\) & \(0.0447\) & \(-0.8049\) & \(0.0121\) & \(-0.8366\) & \(0.0108\) & 88.1 & 91.6 \\
 & \((0.0501)\) & \((0.0405)\) & \((0.2010)\) & \((0.0476)\) & \((0.2348)\) & \((0.0509)\) &  &  \\
64 & \(-0.2567\) & \(0.0449\) & \(-0.9011\) & \(0.0044\) & \(-0.9163\) & \(0.0031\) & 93.5 & 93.8 \\
 & \((0.0505)\) & \((0.0427)\) & \((0.2246)\) & \((0.0493)\) & \((0.2590)\) & \((0.0524)\) &  &  \\
128 & \(-0.2493\) & \(0.0435\) & \(-0.9468\) & \(0.0014\) & \(-0.9599\) & \(0.0008\) & 93.8 & 93.8 \\
 & \((0.0487)\) & \((0.0430)\) & \((0.2334)\) & \((0.0507)\) & \((0.2610)\) & \((0.0539)\) &  &  \\
256 & \(-0.2424\) & \(0.0478\) & \(-0.9639\) & \(0.0027\) & \(-0.9715\) & \(0.0025\) & 93.4 & 93.2 \\
 & \((0.0471)\) & \((0.0433)\) & \((0.2431)\) & \((0.0491)\) & \((0.2796)\) & \((0.0531)\) &  &  \\
\bottomrule
\end{tabular*}
\end{table}
Across the four grids, half-window SFMO reduces the empirical variance relative to FML by \(20.0\%\)--\(26.7\%\) for \(\widehat\alpha\) and \(11.6\%\)--\(14.5\%\) for \(\widehat\beta\), with smaller root mean squared errors for both coefficients on every grid.
\subsection{Out-of-sample portfolio performance}\label{sec:trading-sim}
We now estimate volatility for both learning and trading. With \(x_0=1\) and \(z=1.20^{21/252}\), we consider all 21 combinations of \(\beta_0\in\{-5,-3,-1,0,1,3,5\}\) and \(\beta_1\in\{0.10,0.20,0.40\}\). To limit extreme returns, both trading experiments truncate \(Y\) to \(\bar Y\pm6\nu/\sqrt{2\kappa}\) in the stock drift and diffusion coefficients.
\par In each of 50 independent repetitions per design, we train on 23 months of prices and generate 20 independent one-month price paths conditional on the final training state, with 50 wealth paths per price path. We estimate spot volatility by the square root of annualized RV over the last 60 one-minute log returns (252 days of 390 minutes per year). At the open we use the previous day's last hour.
\par Pairing SVPI and SVAC with each of SFMO and FML gives four structural methods. All fit the exponential-quadratic family at the training estimates of \(\nu\) and \(\eta\). In the trading simulations and empirical study, SVAC uses the leverage-corrected actor direction in \eqref{eq:ac-actor-direction}.
\par The three constant-volatility benchmarks adapt the code of \citet{wang2020nicontinuous} for exploratory mean--variance learning (EMV) and \citet{jia2022pgac} for actor--critic learning (CVAC). CVAC-MO and CVAC-ML share the actor update and fit the critic by one-step martingale orthogonality and martingale loss, respectively.
\par Under policy sampling, we draw holdings hourly at the estimated multiplier \(w\) without fees. For Kullback--Leibler (KL) projection, we set \(w_m=2z\) and choose the target \(\pi=\mathcal N(\mu,v)\) subject to a second-moment bound on holdings. Given the fitted law \(\widehat\pi=\mathcal N(\widehat\mu,\widehat v)\), we minimize the average across accounts of
\begin{equation}\label{eq:empirical-kl-divergence}
 D_{\mathrm{KL}}(\pi\|\widehat\pi)
 =\tfrac12\left\{\log\frac{\widehat v}{v}
 +\frac{v+(\mu-\widehat\mu)^2}{\widehat v}-1\right\}.
\end{equation}
We optimize the fraction of the adjustment toward the target at fees of 0 and 5 basis points (bp) on turnover.
\par For discounted month-end wealth \(X_T\) after fees, we average the first two moments equally over the 50 fits to compute the annualized Sharpe ratio (SR)
\begin{equation}
\mathrm{SR}=\sqrt{12}\,\frac{\widehat{\mathbb E}[X_T]-1}
{\sqrt{\widehat{\operatorname{Var}}(X_T)}}.
\label{eq:monthly-sr}
\end{equation}
Among the seven learners, structural methods rank first or tie for first in 20 of 21 designs under policy sampling and all 21 under KL projection at 5 bp (Tables~\ref{tab:simulation-direct-no-fee} and~\ref{tab:simulation-kl-fee}). Averaged over designs, \(|\widehat{\mathbb E}[X_T]-z|\) ranges across structural methods from 67 to 70 bp and from 354 to 355 bp, respectively.
\begin{longtable}{rrrrrrrrrr}
\caption{Annualized Sharpe ratios in simulations with policy sampling (0 bp)}
\label{tab:simulation-direct-no-fee}\\
\toprule
\(\beta_0\) & \(\beta_1\) & EMV & \shortstack{CVAC-\\MO} & \shortstack{CVAC-\\ML} & \shortstack{SVPI-\\SFMO} & \shortstack{SVPI-\\FML} & \shortstack{SVAC-\\SFMO} & \shortstack{SVAC-\\FML} & \shortstack{True state\\and\\parameters} \\
\midrule
\endfirsthead
\toprule
\(\beta_0\) & \(\beta_1\) & EMV & \shortstack{CVAC-\\MO} & \shortstack{CVAC-\\ML} & \shortstack{SVPI-\\SFMO} & \shortstack{SVPI-\\FML} & \shortstack{SVAC-\\SFMO} & \shortstack{SVAC-\\FML} & \shortstack{True state\\and\\parameters} \\
\midrule
\endhead
-5 & 0.10 & 0.60 & 0.91 & 0.91 & 2.99 & 2.99 & 3.06 & \textbf{3.07} & 2.97 \\*
-5 & 0.20 & 0.69 & 0.82 & 0.82 & 3.51 & \textbf{3.54} & 3.50 & 3.52 & 3.52 \\*
-5 & 0.40 & 0.78 & 1.12 & 1.12 & 3.63 & \textbf{3.65} & 3.56 & 3.57 & 3.42 \\
-3 & 0.10 & 0.26 & 1.01 & 1.00 & \textbf{2.88} & \textbf{2.88} & \textbf{2.88} & \textbf{2.88} & 2.98 \\*
-3 & 0.20 & 0.32 & 0.74 & 0.74 & \textbf{2.46} & \textbf{2.46} & 2.44 & 2.44 & 2.61 \\*
-3 & 0.40 & 0.27 & 0.83 & 0.83 & 3.33 & \textbf{3.34} & 3.28 & 3.28 & 3.21 \\
-1 & 0.10 & 0.01 & 0.25 & 0.24 & 0.78 & 0.81 & \textbf{1.04} & \textbf{1.04} & 1.21 \\*
-1 & 0.20 & 0.02 & 0.27 & 0.27 & 0.65 & 0.61 & \textbf{0.90} & \textbf{0.90} & 1.12 \\*
-1 & 0.40 & 0.06 & 0.42 & 0.41 & 1.34 & \textbf{1.35} & 1.34 & \textbf{1.35} & 1.61 \\
0 & 0.10 & \textbf{0.01} & 0.00 & 0.00 & $-0.17$ & $-0.18$ & $-0.13$ & $-0.13$ & 0.09 \\*
0 & 0.20 & $-0.01$ & 0.04 & 0.03 & 0.32 & \textbf{0.37} & 0.32 & 0.32 & 0.38 \\*
0 & 0.40 & 0.00 & $-0.02$ & $-0.02$ & 0.28 & 0.21 & \textbf{0.49} & \textbf{0.49} & 0.87 \\
1 & 0.10 & 0.00 & 0.08 & 0.09 & \textbf{0.69} & 0.52 & 0.43 & 0.42 & 0.88 \\*
1 & 0.20 & 0.04 & 0.16 & 0.16 & \textbf{0.31} & \textbf{0.31} & 0.30 & 0.30 & 0.52 \\*
1 & 0.40 & $-0.03$ & \textbf{0.02} & \textbf{0.02} & $-0.08$ & $-0.01$ & \textbf{0.02} & 0.01 & 0.13 \\
3 & 0.10 & 0.15 & 0.86 & 0.86 & 1.84 & \textbf{1.86} & 1.81 & 1.81 & 2.51 \\*
3 & 0.20 & 0.18 & 0.70 & 0.70 & \textbf{1.86} & \textbf{1.86} & 1.82 & 1.81 & 2.18 \\*
3 & 0.40 & 0.17 & 0.88 & 0.87 & 2.19 & \textbf{2.24} & 2.14 & 2.14 & 2.47 \\
5 & 0.10 & 0.67 & 1.11 & 1.11 & 2.59 & 2.60 & 2.63 & \textbf{2.64} & 3.04 \\*
5 & 0.20 & 0.59 & 1.11 & 1.11 & 1.92 & \textbf{1.94} & 1.86 & 1.86 & 2.63 \\*
5 & 0.40 & 0.56 & 0.90 & 0.90 & 2.79 & 2.85 & \textbf{3.04} & \textbf{3.04} & 3.23 \\
\bottomrule
\end{longtable}
\begin{longtable}{rrrrrrrrr}
\caption{Annualized Sharpe ratios in simulations with KL projection (5 bp)}
\label{tab:simulation-kl-fee}\\
\toprule
\(\beta_0\) & \(\beta_1\) & EMV & \shortstack{CVAC-\\MO} & \shortstack{CVAC-\\ML} & \shortstack{SVPI-\\SFMO} & \shortstack{SVPI-\\FML} & \shortstack{SVAC-\\SFMO} & \shortstack{SVAC-\\FML} \\
\midrule
\endfirsthead
\toprule
\(\beta_0\) & \(\beta_1\) & EMV & \shortstack{CVAC-\\MO} & \shortstack{CVAC-\\ML} & \shortstack{SVPI-\\SFMO} & \shortstack{SVPI-\\FML} & \shortstack{SVAC-\\SFMO} & \shortstack{SVAC-\\FML} \\
\midrule
\endhead
-5 & 0.10 & 0.05 & 0.16 & 0.16 & \textbf{2.19} & \textbf{2.19} & 2.18 & 2.18 \\*
-5 & 0.20 & 0.07 & 0.19 & 0.19 & \textbf{2.56} & \textbf{2.56} & 2.55 & 2.55 \\*
-5 & 0.40 & 0.13 & 0.43 & 0.43 & \textbf{2.84} & \textbf{2.84} & \textbf{2.84} & \textbf{2.84} \\
-3 & 0.10 & 0.05 & 0.32 & 0.31 & 1.97 & 1.97 & \textbf{1.98} & \textbf{1.98} \\*
-3 & 0.20 & 0.04 & 0.10 & 0.10 & \textbf{1.59} & \textbf{1.59} & \textbf{1.59} & \textbf{1.59} \\*
-3 & 0.40 & 0.03 & 0.16 & 0.16 & 1.90 & \textbf{1.91} & 1.90 & 1.90 \\
-1 & 0.10 & $-0.01$ & 0.04 & 0.04 & 0.61 & \textbf{0.63} & 0.59 & 0.59 \\*
-1 & 0.20 & $-0.01$ & 0.07 & 0.07 & 0.79 & \textbf{0.80} & 0.79 & \textbf{0.80} \\*
-1 & 0.40 & $-0.01$ & 0.07 & 0.07 & \textbf{0.97} & \textbf{0.97} & 0.92 & 0.92 \\
0 & 0.10 & 0.00 & 0.00 & 0.00 & 0.00 & 0.00 & \textbf{0.03} & \textbf{0.03} \\*
0 & 0.20 & $-0.03$ & $-0.03$ & $-0.03$ & 0.21 & \textbf{0.23} & 0.18 & 0.18 \\*
0 & 0.40 & $-0.05$ & $-0.05$ & $-0.05$ & 0.04 & 0.00 & \textbf{0.06} & \textbf{0.06} \\
1 & 0.10 & $-0.01$ & 0.01 & 0.01 & \textbf{0.61} & 0.40 & 0.45 & 0.44 \\*
1 & 0.20 & 0.01 & 0.05 & 0.05 & 0.26 & 0.26 & \textbf{0.27} & 0.26 \\*
1 & 0.40 & $-0.01$ & 0.00 & 0.00 & $-0.03$ & \textbf{0.07} & 0.05 & 0.04 \\
3 & 0.10 & 0.02 & 0.11 & 0.11 & 1.84 & 1.84 & \textbf{1.85} & 1.84 \\*
3 & 0.20 & 0.01 & 0.05 & 0.05 & 1.40 & 1.40 & \textbf{1.41} & \textbf{1.41} \\*
3 & 0.40 & 0.01 & 0.28 & 0.28 & 1.93 & \textbf{1.94} & 1.92 & 1.92 \\
5 & 0.10 & 0.12 & 0.40 & 0.40 & 2.90 & 2.90 & \textbf{2.91} & \textbf{2.91} \\*
5 & 0.20 & 0.08 & 0.30 & 0.30 & \textbf{2.76} & \textbf{2.76} & \textbf{2.76} & \textbf{2.76} \\*
5 & 0.40 & 0.08 & 0.22 & 0.22 & 2.14 & \textbf{2.15} & \textbf{2.15} & \textbf{2.15} \\
\bottomrule
\end{longtable}
\subsection{The leverage term in the policy mean}\label{sec:hedge-sim}
We refit each structural method with myopic feedback (MF), omitting the leverage term \(\eta\nu L_{T-t}'(Y)\) from the policy mean in \eqref{eq:case2-policy-main} and its derivatives. We retain the dependence of value and variance on correlation and the mixed term in \eqref{eq:ac-actor-direction}.
\par Under the fee-free sampling design of Section~\ref{sec:trading-sim}, we set \(T=42/252=1/6\), \(z=1.20^T\), \((\beta_0,\beta_1)=(5,0.4)\) and \(\eta\in\{0,-0.4,-0.8\}\). Each of 50 independent pairs shares market paths, initial values and random numbers. We annualize SR using \(\sqrt6\) and obtain percentile intervals from \(20{,}000\) paired bootstrap samples.
\begin{table}[H]
\centering
\caption{Median paired differences in annualized SR relative to myopic feedback (\(95\%\) confidence intervals)}
\label{tab:eta-sensitivity-gain}
\begin{tabular*}{\linewidth}{@{\extracolsep{\fill}}lrrr@{}}
\toprule
Method & \(\eta=0\) & \(\eta=-0.4\) & \(\eta=-0.8\) \\
\midrule
SVPI-SFMO & \(0.000\;[0.000, 0.001]\) & \(0.084\;[0.051, 0.124]\) & \(0.177\;[0.126, 0.232]\) \\
SVPI-FML & \(0.000\;[0.000, 0.001]\) & \(0.088\;[0.048, 0.126]\) & \(0.170\;[0.110, 0.232]\) \\
SVAC-SFMO & \(0.000\;[0.000, 0.000]\) & \(0.124\;[0.097, 0.152]\) & \(0.264\;[0.196, 0.321]\) \\
SVAC-FML & \(0.000\;[0.000, 0.000]\) & \(0.126\;[0.099, 0.146]\) & \(0.236\;[0.189, 0.316]\) \\
\bottomrule
\end{tabular*}
\end{table}
The median gain \(\mathrm{SR}-\mathrm{SR}_{\rm MF}\) increases with the strength of negative correlation (Table~\ref{tab:eta-sensitivity-gain}). At \(\eta=-0.8\), it is \(0.170\)--\(0.177\) for SVPI and \(0.236\)--\(0.264\) for SVAC. Appendix~E gives derivations, trading rules and additional results.

\section{Rolling Evaluation on Seven Assets}\label{sec:empirical}
From January 2021 through December 2025, we refit policies monthly using the preceding 23 months and estimate spot volatility from one-minute log returns over the last completed trading hour. For each asset, all 50 accounts per learning method share the same price path. We compare the four structural methods with the constant-volatility methods of Section~\ref{sec:trading-sim} and a classical mean--variance (MV) portfolio rebalanced monthly.
\par
\begin{figure}[H]
\centering
\includegraphics[width=\linewidth]{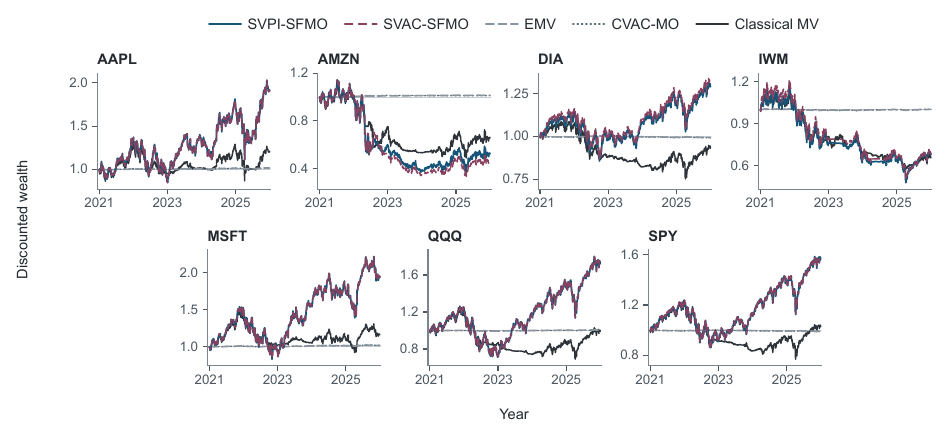}
\caption{Mean discounted wealth at each close for SFMO and benchmarks (5 bp).}
\label{fig:empirical-wealth}
\end{figure}

 In each of Tables~\ref{tab:empirical-no-fee-capped} and~\ref{tab:empirical-one-session}, a structural method ranks first or ties for first on five assets at the reported precision. Figure~\ref{fig:empirical-wealth} shows mean discounted wealth at 5 bp.
\begin{table}[H]
\centering
\caption{Annualized Sharpe ratios for seven assets with policy sampling (0 bp)}
\label{tab:empirical-no-fee-capped}
\begin{tabular}{l*{7}{r}}
\toprule
Method & AAPL & AMZN & DIA & IWM & MSFT & QQQ & SPY \\
\midrule
EMV & 0.01 & \textbf{0.01} & \(-0.08\) & \textbf{0.02} & 0.13 & 0.00 & 0.03 \\
CVAC-MO & \(-0.02\) & \textbf{0.01} & \(-0.08\) & 0.01 & 0.12 & 0.00 & \(-0.02\) \\
CVAC-ML & \(-0.02\) & \textbf{0.01} & \(-0.08\) & 0.01 & 0.12 & 0.00 & \(-0.02\) \\
SVPI-SFMO & 0.67 & \(-0.31\) & 0.35 & \(-0.34\) & 0.76 & 0.54 & 0.52 \\
SVPI-FML & \textbf{0.72} & \(-0.30\) & \(-0.21\) & \(-0.46\) & \textbf{0.79} & 0.53 & 0.45 \\
SVAC-SFMO & 0.63 & \(-0.19\) & \textbf{0.39} & \(-0.21\) & 0.68 & \textbf{0.61} & \textbf{0.61} \\
SVAC-FML & 0.58 & \(-0.29\) & \textbf{0.39} & \(-0.40\) & 0.63 & 0.58 & \textbf{0.61} \\
Classical MV & 0.30 & \(-0.22\) & \(-0.08\) & \(-0.55\) & 0.26 & 0.06 & 0.11 \\
\bottomrule
\end{tabular}
\end{table}
\begin{table}[H]
\centering
\caption{Annualized Sharpe ratios for seven assets with KL projection (5 bp)}
\label{tab:empirical-one-session}
\begin{tabular}{l*{7}{r}}
\toprule
Method & AAPL & AMZN & DIA & IWM & MSFT & QQQ & SPY \\
\midrule
EMV & 0.04 & \textbf{0.10} & \(-0.09\) & 0.02 & 0.03 & 0.07 & \(-0.09\) \\
CVAC-MO & 0.03 & 0.07 & \(-0.09\) & \textbf{0.03} & 0.03 & 0.03 & \(-0.11\) \\
CVAC-ML & 0.03 & 0.07 & \(-0.09\) & \textbf{0.03} & 0.03 & 0.03 & \(-0.11\) \\
SVPI-SFMO & \textbf{0.59} & \(-0.31\) & 0.40 & \(-0.29\) & \textbf{0.63} & \textbf{0.59} & \textbf{0.61} \\
SVPI-FML & \textbf{0.59} & \(-0.37\) & \(-0.33\) & \(-0.09\) & \textbf{0.63} & \textbf{0.59} & 0.19 \\
SVAC-SFMO & \textbf{0.59} & \(-0.38\) & \textbf{0.42} & \(-0.28\) & \textbf{0.63} & \textbf{0.59} & \textbf{0.61} \\
SVAC-FML & \textbf{0.59} & \(-0.55\) & \textbf{0.42} & \(-0.32\) & \textbf{0.63} & \textbf{0.59} & \textbf{0.61} \\
Classical MV & 0.30 & \(-0.22\) & \(-0.09\) & \(-0.56\) & 0.25 & 0.06 & 0.11 \\
\bottomrule
\end{tabular}
\end{table}
Overall, the empirical results support combining high-frequency volatility estimation with structural learning to improve out-of-sample risk-adjusted performance. Estimated spot volatility and return--volatility dependence provide time-varying risk information for value and policy learning. Gains over the constant-volatility learning benchmarks appear across multiple assets with both critic criteria and both policy update methods.

\section*{Supplementary Materials}
The supplement contains additional assumptions, proofs, and numerical results.

\end{document}